\documentclass[preprint,10pt]{elsarticle}
\usepackage[T1]{fontenc}
\usepackage[utf8]{inputenc}
\usepackage{microtype,graphicx,booktabs,amsmath,amssymb,mathtools,multirow,array,tabularx,url}
\usepackage{newtxtext,newtxmath}
\usepackage{geometry}
\usepackage[colorlinks=true,citecolor=blue,linkcolor=blue,urlcolor=blue]{hyperref}
\journal{Biomedical Engineering Manuscript}
\begin{document}
\begin{frontmatter}
\title{Acquisition-Consistent Evidence Assessment for Local Findings in Sparse-View Computed Tomography}
\author[allen]{Oliver Bennett}
\author[allen]{Emily Carter}
\author[allen]{Thomas Clark}
\author[allen]{Daniel Miller\corref{cor1}}
\cortext[cor1]{Corresponding author.}

\address[allen]{University of Twente}
\begin{abstract}
\textbf{Background:} Sparse-view computed tomography (CT) can introduce spatially structured artifacts that resemble small focal abnormalities. A high-confidence image-based prediction is therefore insufficient to establish that the evidence underlying a candidate finding is stable under changes in angular sampling.

\textbf{Methods:} We develop ViewGuard, a lightweight evidence assessment framework that combines reconstruction from all acquired angles with two reconstructions from complementary interleaved angular subsets. A shared regional classifier estimates evidence within each subset, and a validation-fitted fusion model combines the full-acquisition score, subset mean, and disagreement. A separate review-priority score evaluates whether disagreement adds information beyond classifier confidence. We performed a computational study with 480 thoracic cases, including a held-out set of 80 cases, across 12, 24, and 48 projection angles.

\textbf{Results:} At 12 views, fusion achieved an AUROC of 0.922 and a Brier score of 0.111, compared with 0.920 and 0.122 for the all-acquired reconstruction classifier. At 24 and 48 views, fusion did not improve AUROC or Brier score. Adding subset disagreement to confidence did not improve selective classification at the sampled retention fractions. Paired bootstrap intervals for AUROC differences included zero at all budgets.

\textbf{Interpretation:} Complementary angular reconstructions provide an explicit representation of regional evidence stability without collecting additional projections. The findings identify conditions and limitations for evaluation across CT acquisitions.
\end{abstract}
\begin{keyword}
Sparse-view computed tomography \sep Regional evidence \sep Acquisition consistency \sep Selective prediction \sep Medical artificial intelligence
\end{keyword}
\end{frontmatter}
\section{Introduction}
Computed tomography reconstructs spatially distributed attenuation from measurements collected at multiple projection angles. When the angular sampling is sparse, the inverse problem is incompletely constrained and reconstruction artifacts may overlap diagnostically relevant structures. Classical reconstruction methods expose the relationship between angular sampling and image quality \citep{kak1988,shepp1974}, while regularized reconstruction addresses incomplete measurements through additional constraints \citep{sidky2008}. More recent work uses learned representations to improve reconstruction from limited observations. In particular, frequency-aware regularization of neural fields motivates explicit consideration of spatial frequency behavior in sparse-view CT \citep{hu2026taming}. Reconstruction quality, however, does not necessarily establish whether a specific local finding is reliable enough to support a downstream decision.

A local prediction can be correct for the wrong reason. A classifier operating on a single reconstruction may associate streaks, local contrast, or anatomical boundaries with the target finding. Global image similarity and reconstruction error summarize a large number of pixels and may not reveal a failure concentrated in a small candidate region. Instability of learned reconstruction under input perturbations provides a related reason to distinguish attractive image appearance from reliable evidence \citep{antun2020}. The clinical relevance of the distinction is especially pronounced for small findings that occupy only a fraction of the imaging field.

Recent evidence-oriented medical imaging studies connect radiographic reasoning to evidence generation \citep{xi2026radiographic} and relate report findings to spatial segmentation \citep{xi2026grounding}. These directions motivate a complementary question: once a candidate location has been identified, can the acquired measurements provide an internal check on the stability of the local evidence? We do not attempt to generate a report, predict an unobserved projection, or discover lesions without a candidate region. Instead, we focus on classifying a supplied candidate while making sampling sensitivity explicit.

\begin{figure}[t]\centering\includegraphics[width=\linewidth]{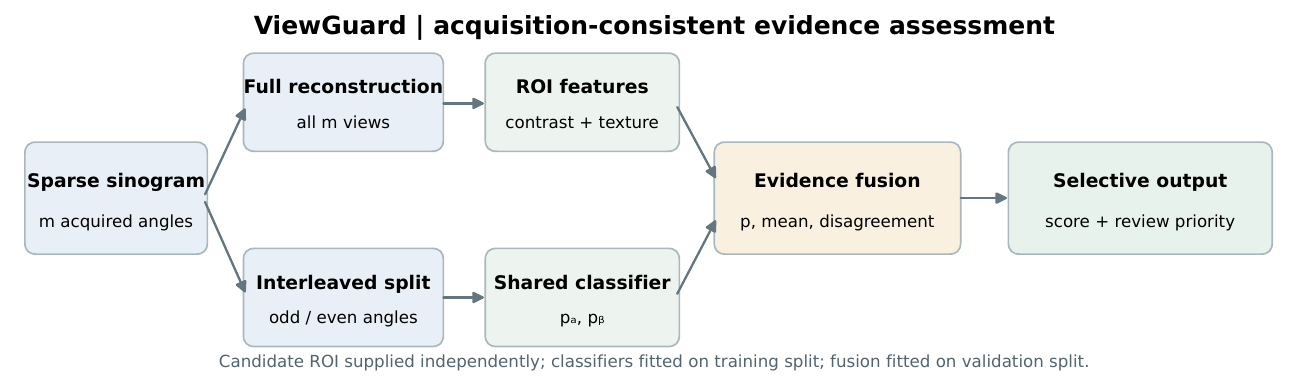}\caption{Overview of ViewGuard. Acquired angular samples are reused in complementary reconstructions; regional feature classifiers and a validation-fitted fusion model produce a candidate score and a review priority. The candidate region is supplied externally.}\label{fig:overview}\end{figure}

We propose ViewGuard (Fig.~\ref{fig:overview}), a two-stream acquisition-consistent evidence assessment framework. The first stream uses all acquired angles; the second forms complementary angular subsets. Both subsets preserve the overall angular span but contain different measurements. We extract regional contrast and texture statistics and use a shared classifier to compare the two subset predictions. Their disagreement is recorded explicitly, rather than hidden in an average prediction. A compact fusion model then integrates the full-acquisition score and the subset statistics. This architecture is lightweight so that the contribution of the evidence representation can be examined directly.

A core question is how subset disagreement relates to local evidence stability under different angular budgets. We evaluate this across positive and negative candidate regions and compare the same underlying case across multiple angular budgets. We also assess whether the disagreement statistic identifies cases that should receive manual review against a confidence-only ranking.

The study contributes (i) an acquisition-partitioned representation of regional evidence; (ii) an experiment separating base classification, evidence fusion, and selective prediction; and (iii) an analysis of where additional evidence statistics do and do not help.

\section{Related work}
\textbf{Sparse acquisition and reconstruction.} Limited angular sampling changes the conditioning of the tomographic inverse problem. Filtered backprojection (FBP) provides a transparent reference because its output is directly linked to the measured projections and reconstruction filter \citep{kak1988}. Iterative methods and learned neural representations can reduce certain artifacts, but they add assumptions that may affect local evidence. Public reconstruction benchmarks such as LoDoPaB-CT \citep{leuschner2021} provide important settings for future comparisons; low photon count and sparse angular sampling should nevertheless be treated as distinct acquisition perturbations.

\textbf{Evidence-oriented medical image analysis.} Report-grounded segmentation and evidence generation emphasize relationships between clinical concepts and visual observations \citep{xi2026grounding,xi2026radiographic}. We retain this separation between a clinical question and its supporting image evidence, using measurement partitioning rather than language supervision. A candidate region is supplied by an upstream detector or reader, and the classifier evaluates whether a local finding is present at that location.

\textbf{Predictive uncertainty and selective inference.} Calibration and uncertainty estimates are complementary to discrimination \citep{guo2017,lakshminarayanan2017}. A selective classifier allows uncertain examples to be withheld and measures the risk among retained predictions \citep{geifman2017}. ViewGuard does not estimate a Bayesian posterior distribution over reconstruction errors. Its disagreement is an operational sensitivity measure under a fixed partitioning protocol; both subsets may share systematic errors and both may omit the same information. The selective analysis therefore evaluates disagreement alongside classifier confidence.

\section{Materials and methods}
\subsection{Acquisition and regional representation}
Let $x\in\mathbb{R}^{N\times N}$ be an attenuation field, $\Theta_m=\{j\pi/m\}_{j=0}^{m-1}$ the angular grid, and $\mathcal{R}_{\Theta_m}$ the discrete parallel-beam Radon transform. The measured data are modeled as
\begin{equation}
 y_m=\mathcal{R}_{\Theta_m}x+\epsilon,\qquad \epsilon\sim\mathcal{N}(0,\sigma^2 I).
\end{equation}
We apply a ramp-filtered backprojection operator $\mathcal{B}$ to obtain $\hat x_m=\mathcal{B}_{\Theta_m}(y_m)$. Intensities are normalized to common units, and projection-domain noise is modeled as additive Gaussian noise.

The interleaved index sets $A=\{0,2,\ldots,m-2\}$ and $B=\{1,3,\ldots,m-1\}$ are complementary for even $m$. We reconstruct $\hat x_A$ and $\hat x_B$ from the respective subsets using their correct angular coordinates. Their projection sets do not overlap, but the underlying anatomy is identical and the same full acquisition is used by the first stream. The streams therefore should not be considered statistically independent. The design holds the acquired view count fixed: it changes only how the existing measurements are reconstructed and compared.

Let $R$ denote the supplied circular candidate region and $H$ its surrounding annular reference region. For a reconstruction $z$, define
\begin{equation}
 \psi(z,R,H)=\left[\mu_R-\mu_H,\ Q_{0.9,R}-Q_{0.5,H},\ s_R,\ s_H\right]^\top,
\end{equation}
where $\mu$ is mean intensity, $Q$ is an empirical quantile and $s$ is the population standard deviation. The first two features characterize regional contrast, while the last two describe local intensity dispersion. The annular reference partially reduces global intensity offsets but can include adjacent structures. We do not optimize its geometry using the test labels.

\begin{figure}[t]\centering\includegraphics[width=\linewidth]{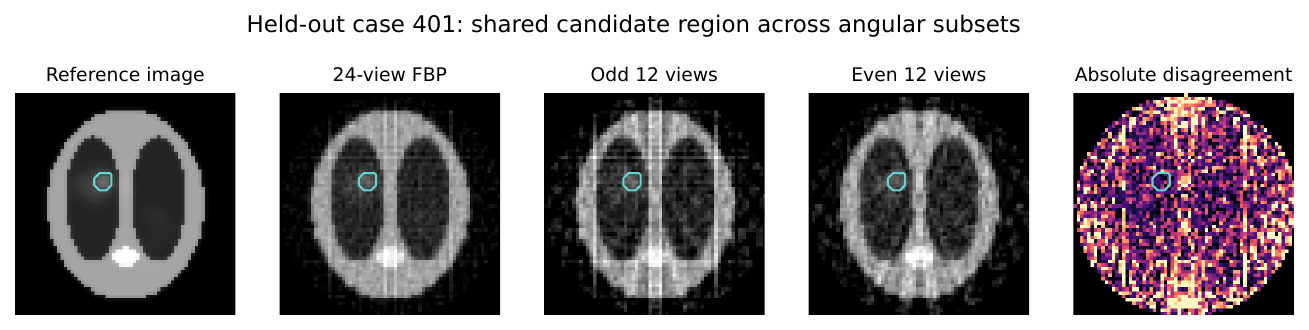}\caption{Reconstructions of held-out case 401 at 24 acquired views. Cyan contours indicate the supplied candidate region. The two subsets contain 12 interleaved views each; the last panel shows their absolute pixelwise difference.}\label{fig:phantom}\end{figure}

\subsection{Evidence classifiers and fusion}
We use logistic classifiers with standardized inputs. Given feature vector $v$, the score is $g(v)=\operatorname{sigmoid}(w^\top\tilde v+b)$, where $\tilde v$ uses means and variances estimated exclusively from the relevant fitting partition. The full-acquisition classifier $g_F$ is trained with features $\psi(\hat x_m,R,H)$. The shared subset classifier $g_S$ is trained on the concatenation of odd and even subset features from training cases, assigning each the underlying case label. For a test case, the three probabilities are
\begin{equation}
 p=g_F(\psi(\hat x_m,R,H)),\qquad
 p_A=g_S(\psi(\hat x_A,R,H)),\quad p_B=g_S(\psi(\hat x_B,R,H)).
\end{equation}
The symmetric summary $\bar p=(p_A+p_B)/2$ removes the arbitrary order of the two partitions, and $\delta=|p_A-p_B|$ measures the magnitude of score disagreement. The fusion vector is $h=[p,\bar p,\delta]^\top$. A second standardized logistic classifier $g_V$ is fit on a disjoint validation partition using frozen base classifiers, yielding $q=g_V(h)$. This two-stage design prevents the fusion model from learning directly from in-sample predictions of the first-stage models. All logistic models use inverse regularization strength $C=1$, a maximum of 1000 solver iterations and the default scikit-learn logistic solver \citep{pedregosa2011}. Separate models are fitted for each angular budget.

The fusion classifier is free to assign any coefficient to disagreement. A large difference can arise from a local structure that is recovered differently across subsets, as well as from an artifact; conversely, a small difference does not guarantee correctness when reconstructions share similar artifacts or omissions. These considerations motivate comparing selective inference scores directly on the held-out data.

\subsection{Review priority and decision protocol}
The binary candidate decision is $\hat c=\mathbf{1}[q\ge 0.5]$. We rank review priority using two alternative scores:
\begin{equation}
 u_{\mathrm{conf}}=1-|2q-1|,\qquad
 u_{\mathrm{joint}}=1-|2q-1|+\delta.
\end{equation}
Higher values indicate higher review priority. The joint score uses unit weight on disagreement without tuning on the test set. At retention fraction $\gamma$, the lowest-priority $\lceil\gamma n\rceil$ examples are retained and their binary error rate is computed. All predictions remain unchanged; selection affects only which examples are included. We consider retention fractions of 0.25, 0.50, 0.75, and 1.00.

\section{Experimental design}
\subsection{Thoracic cohort and reconstruction setup}
We evaluated 480 thoracic cases at $64\times64$ resolution using a fixed random seed, comprising an elliptical body contour, paired low-attenuation lung regions, a posterior structure, and seven background variations. The body semi-axes are sampled from $[0.72,0.84]$ and $[0.78,0.90]$ in a normalized field of view $[-1,1]^2$. The two lung regions have horizontal centers at $\pm0.30$, vertical center $-0.05$, and semi-axes 0.25 and 0.57.

A candidate center is sampled in one of the two lung compartments, with horizontal magnitude in $[0.20,0.39]$ and vertical coordinate in $[-0.37,0.28]$. Candidate radius $r$ is sampled uniformly from $[0.045,0.105]$. A binary label is sampled with equal probability: positive cases include a focal insert with amplitude in $[0.07,0.22]$ and standard deviation $r/1.5$, whereas negative cases have no insert. Both classes retain a candidate location and the same regional-feature procedure. The candidate region is the disk of radius $r$ and its surrounding reference is the region between $1.5r$ and $2.4r$.

Each case is reconstructed at each angular budget, $m\in\{12,24,48\}$, with projection-domain Gaussian noise of standard deviation 0.18 independently sampled per budget. Reconstructions are computed using the Radon and inverse Radon functions in scikit-image \citep{vanderwalt2014}. The odd and even streams reuse the corresponding projections. Figure~\ref{fig:phantom} shows a case from the held-out partition; the absolute difference image is displayed for visual comparison and is not supplied as an input feature to the classifier.

\begin{table}[t]\centering\caption{Experimental partitions and angular sampling across budgets, with no overlap between fitting and test partitions.}\label{tab:design}\begin{tabular}{lrrl}\toprule Partition & IDs & Cases & Purpose\\\midrule Training & 0--319 & 320 & Base and subset classifiers\\ Validation & 320--399 & 80 & Fusion classifier fitting\\ Test & 400--479 & 80 & Held-out evaluation\\\midrule Acquisition budget & \multicolumn{2}{c}{12 / 24 / 48} & Total acquired angles\\ Subset size & \multicolumn{2}{c}{6 / 12 / 24} & Angles per reconstruction\\\bottomrule\end{tabular}\end{table}

\subsection{Comparators and analysis}
The first comparator is the classifier using the reconstruction from all acquired projections (All-acquired FBP), using the same sparse acquisition as ViewGuard. The second comparator is the mean of the two subset probabilities (Split-view mean), testing whether averaging complementary views is sufficient. ViewGuard combines both streams and disagreement. All methods use identical candidate locations, acquisition budgets, regional feature definitions, and test cases. The base and subset classifiers are not refitted for fusion.

AUROC measures ranking of positive above negative candidates, and average precision (AUPRC in the tables) summarizes precision--recall behavior. The Brier score is the mean squared difference between the binary label and predicted probability. Accuracy is evaluated at 0.5. We use 2000 paired stratified bootstrap replicates for AUROC and Brier differences between ViewGuard and the all-acquired comparator. Positive and negative case IDs are sampled separately with replacement; identical indices are used for both methods within a replicate. Percentile intervals are conditional on the fitted classifiers and do not capture training variability.

\section{Results}
\subsection{Candidate discrimination and probability error}
\begin{figure}[t]\centering\includegraphics[width=\linewidth]{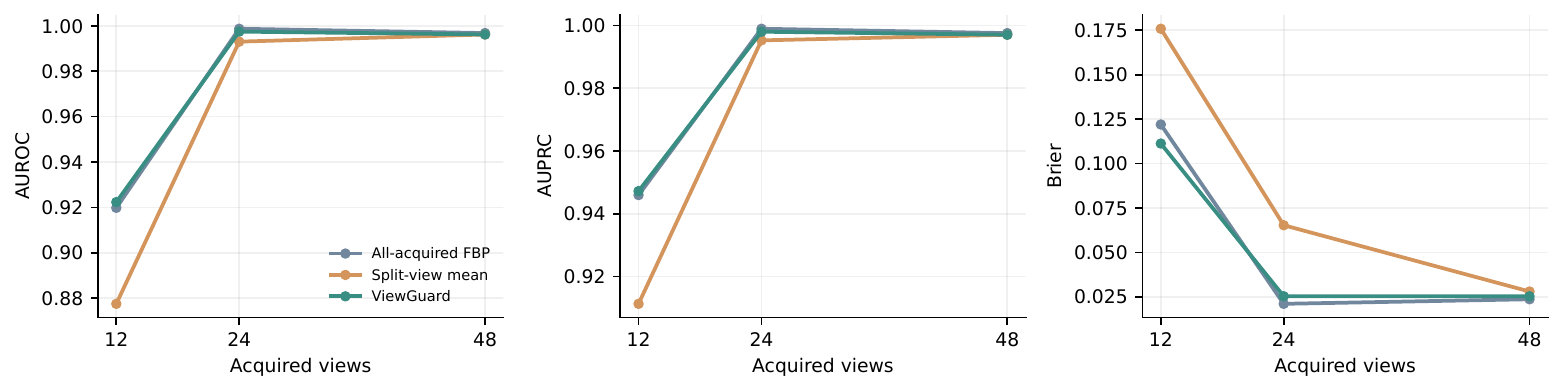}\caption{Discrimination and probability error across acquired angular budgets in the held-out evaluation. Values correspond to Table~\ref{tab:main}. Higher AUROC and average precision are favorable; lower Brier score is favorable.}\label{fig:perf}\end{figure}

All 480 cases yielded nonempty candidate and reference regions; 237 were positive. The held-out partition contained 44 positive and 36 negative candidates. Table~\ref{tab:main} presents the results from the computational experiment. Figure~\ref{fig:perf} summarizes the dependence on angular budget. The all-acquired classifier performs better than the split-view mean at 12 views, indicating that partitioning sacrifices useful spatial information at this budget. Fusion slightly improves AUROC and reduces Brier score relative to the all-acquired classifier at 12 views without changing thresholded accuracy. At 24 views, fusion accuracy is higher by one correctly classified case, while AUROC and Brier score are slightly lower. At 48 views, fusion does not improve any of these three metrics relative to the all-acquired classifier.

\begin{table}[t]\centering\caption{Held-out classification results (80 cases per budget). AUPRC denotes average precision. All values are computed by the accompanying Python program.}\label{tab:main}\begin{tabular}{rlrrrr}\toprule Views & Method & AUROC $\uparrow$ & AUPRC $\uparrow$ & Brier $\downarrow$ & Accuracy $\uparrow$\\\midrule
12 & All-acquired FBP & 0.920 & 0.946 & 0.122 & 0.825 \\
 & Split-view mean & 0.878 & 0.911 & 0.176 & 0.738 \\
 & ViewGuard & 0.922 & 0.947 & 0.111 & 0.825 \\
\midrule
24 & All-acquired FBP & 0.999 & 0.999 & 0.021 & 0.963 \\
 & Split-view mean & 0.993 & 0.995 & 0.065 & 0.963 \\
 & ViewGuard & 0.997 & 0.998 & 0.025 & 0.975 \\
\midrule
48 & All-acquired FBP & 0.997 & 0.998 & 0.024 & 0.975 \\
 & Split-view mean & 0.996 & 0.997 & 0.028 & 0.963 \\
 & ViewGuard & 0.996 & 0.997 & 0.025 & 0.975 \\
\bottomrule

\end{tabular}\end{table}

The paired 95\% bootstrap intervals for the fusion-minus-baseline AUROC difference were approximately $[-0.014,0.019]$, $[-0.006,0.000]$, and $[-0.006,0.003]$ at 12, 24, and 48 views. The corresponding Brier differences were $-0.0107$, $0.0043$, and $0.0017$. The interval at 12 views for the Brier difference was approximately $[-0.0218,0.0000]$, with the unrounded upper bound slightly above zero. These intervals span small changes or no difference across budgets, and discrimination approaches saturation at larger view counts.

\subsection{Selective prediction}
\begin{figure}[t]\centering\includegraphics[width=\linewidth]{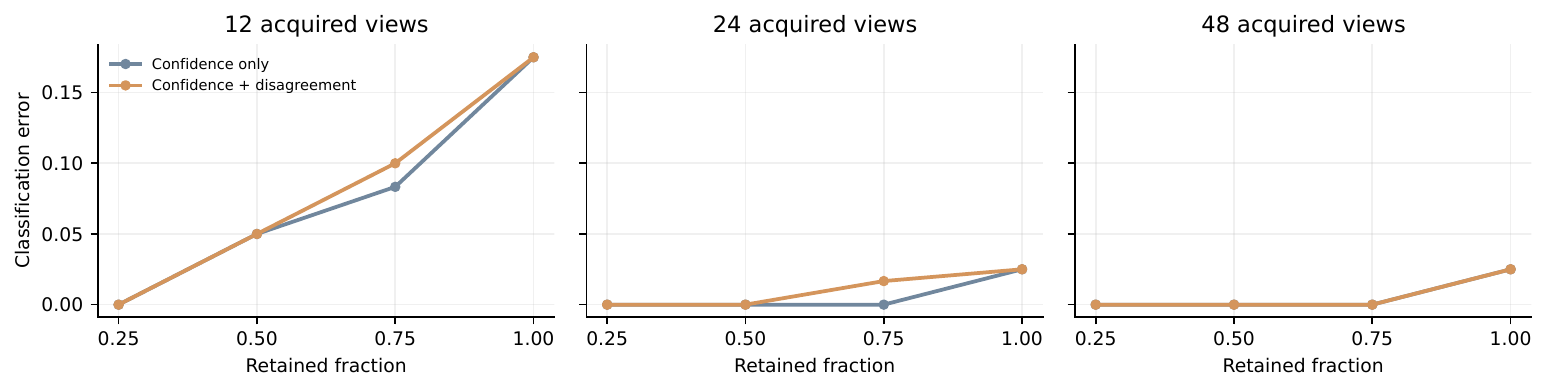}\caption{Selective classification using confidence alone or confidence plus subset disagreement. Plotted points show retained-set errors in the held-out evaluation; curves connect discrete retention fractions for readability.}\label{fig:risk}\end{figure}

Figure~\ref{fig:risk} shows retained-set error for the two review rankings. At 12 acquired views, retaining 50\% of cases yields 5.0\% error for either confidence-only or joint ranking. At 75\% retention, the confidence-only ranking yields 8.3\% error, while the joint ranking yields 10.0\%. At 24 views, the confidence-only ranking has no errors among the retained 60 cases at 75\% retention, whereas the joint ranking retains one error. At 48 views, both rankings retain no errors at the three partial coverage points. Adding disagreement therefore does not improve error among retained cases at any sampled partial retention point in this evaluation. Full-coverage error is identical for both rankings because their classifier predictions are identical.

A feature can affect probability estimates without improving error ranking among retained cases, and vice versa. Here the modest probability change at 12 views does not improve selective ranking. One possible factor is that subset probability differences also vary for positive cases whose contrast differs across reconstructions; another is shared systematic behavior across subset classifiers when handling similar artifacts.

\section{Discussion}
\subsection{Evidence stability is not evidence correctness}
ViewGuard exposes how a candidate score changes when the same angular acquisition is partitioned. It does not reconstruct unobserved projections or establish causality between a particular region and a clinical label. Complementary views can differ due to sampling artifacts, noise, or neighboring anatomy, while shared artifacts can yield similar scores across subsets. Accordingly, a small $\delta$ does not by itself confirm a finding. In these results, the joint review-priority score did not outperform confidence at the evaluated retention fractions.

This distinction parallels the difference between a localized finding and the consistency of supporting evidence across angular subsets. Report-oriented grounding \citep{xi2026grounding} and evidence-generating models \citep{xi2026radiographic} motivate explicit evidence representations, while acquisition partitioning checks measurement consistency across views. ViewGuard can also be paired with frequency-regularized reconstruction approaches \citep{hu2026taming}, though the present evaluation uses FBP directly.

\subsection{Extension to clinical acquisition and reconstruction}
Clinical evaluation requires an independently defined set of candidate regions, including true findings and false candidates. Reader-defined regions or frozen detector outputs should remain separate from reference evaluation labels, and candidate size or location must not be taken from reference masks at test time. Reconstruction evaluation should preserve raw measurements, acquisition geometry, and reconstruction settings; when raw projections are unavailable, forward projection from reconstructed images can be tested while accounting for differences from native sparse acquisitions.

For volumetric imaging, complementary views are defined along scanner trajectories rather than independent two-dimensional slices, and subset reconstructions can alter noise correlations and spatial resolution depending on pitch, geometry, and kernel. Regional features can also be replaced with learned 3D representations when baselines and fusion models share comparable training data and compute, including capacity-matched non-partitioned comparators.

Evaluation across clinical cohorts should report candidate-level sensitivity, false-positive rate per scan, size-stratified performance, and calibration under scanner or site shift, using patient-level bootstrapping when multiple findings occur in a study. Review thresholds should be evaluated with respect to both deferred workload and retained-set error, accounting for cases where disagreement reflects atypical true pathology.

\subsection{Limitations and reproducibility}
The present setup uses simplified 2D geometry, focal inserts, and normalized parallel-beam projections with additive projection noise rather than scanner physics, polychromatic attenuation, scatter, motion, or clinical dose calibration. No identifiable patient records were used. The held-out partition contains 80 cases, paired intervals are conditional on the fitted models, and separate models are trained per angular budget rather than across budgets.

The workflow computes two subset reconstructions and corresponding regional features in addition to the full reconstruction; runtime latency, memory, and energy costs are measured separately from angular acquisition count. Further evaluation across additional partitions, budgets, and repeated seeds can clarify where subset disagreement adds value alongside classifier confidence.

\section{Conclusions}
ViewGuard separates a candidate prediction from its stability across complementary angular reconstructions. In this evaluation across 12, 24, and 48 views, fusion showed a small numerical change in AUROC and Brier score at 12 views without consistent gains at higher budgets or improvements in selective ranking. These results clarify where acquisition-partitioned evidence helps and where further study is needed.

\paragraph{Data and code availability.} The accompanying Python code generates the dataset, projections, regional features, classifier predictions, numerical summaries, and figures. Feature tables, predictions, and aggregate metrics are included; no identifiable patient data are distributed.
\paragraph{Ethics statement.} This evaluation uses computationally generated data only and involves no human participants or identifiable data.
\paragraph{Author information.} Author names, affiliations, funding, and competing-interest declarations should be completed prior to submission. Bibliographic entries for the 2026 references should be verified prior to submission.
\bibliographystyle{elsarticle-harv}
\bibliography{references}

@article{xi2026radiographic,
  title={A radiographic world model for clinical reasoning and evidence generation},
  author={Xi, Suyang and Hu, Songtao and Wang, Shansong and Safari, Mojtaba and del Balzo, Luke and Karim, Ehsan Ul and Hu, Mingzhe and Zhang, Kuo and Wang, Tonghe and Weichselbaum, Ralph R and others},
  journal={arXiv preprint arXiv:2609.07719}, year={2026}
}

@article{hu2026taming,
  title={Taming Neural Fields with a Frequency-Lipschitz Curriculum for Sparse-View CT Reconstruction},
  author={Hu, Songtao and Wu, Jingrui and Ding, Hong and Zhu, Fanhao and Liu, Yunhao and Xi, Suyang},
  journal={arXiv preprint arXiv:2611.15652}, year={2026}
}

@article{xi2026grounding,
  title={Grounding radiology report findings into medical image segmentation},
  author={Xi, Suyang and Hu, Songtao and Wang, Shansong and Ding, Hong and Li, Yuheng and He, Wenfeng and Zhang, Kuo and Del Balzo, Luke and Zhong, Chong and Hu, Mingzhe and others},
  journal={npj Digital Medicine}, year={2026}, publisher={Nature Publishing Group UK, London}
}

@book{kak1988,author={Kak, Avinash C. and Slaney, Malcolm},title={Principles of Computerized Tomographic Imaging},publisher={IEEE Press},year={1988}}

@article{shepp1974,author={Shepp, Lawrence A. and Logan, Benjamin F.},title={The Fourier reconstruction of a head section},journal={IEEE Transactions on Nuclear Science},volume={21},number={3},pages={21--43},year={1974}}

@article{sidky2008,author={Sidky, Emil Y. and Pan, Xiaochuan},title={Image reconstruction in circular cone-beam computed tomography by constrained, total-variation minimization},journal={Physics in Medicine and Biology},volume={53},pages={4777--4807},year={2008}}

@article{antun2020,author={Antun, Vegard and Renna, Francesco and Poon, Clarice and Adcock, Ben and Hansen, Anders C.},title={On instabilities of deep learning in image reconstruction and the potential costs of AI},journal={Proceedings of the National Academy of Sciences},volume={117},pages={30088--30095},year={2020}}

@article{leuschner2021,author={Leuschner, Johannes and Schmidt, Maximilian and Baguer, Daniel Otero and Maass, Peter},title={LoDoPaB-CT, a benchmark dataset for low-dose computed tomography reconstruction},journal={Scientific Data},volume={8},pages={109},year={2021}}

@inproceedings{guo2017,author={Guo, Chuan and Pleiss, Geoff and Sun, Yu and Weinberger, Kilian Q.},title={On calibration of modern neural networks},booktitle={ICML},year={2017}}

@inproceedings{lakshminarayanan2017,author={Lakshminarayanan, Balaji and Pritzel, Alexander and Blundell, Charles},title={Simple and scalable predictive uncertainty estimation using deep ensembles},booktitle={NeurIPS},year={2017}}

@inproceedings{geifman2017,author={Geifman, Yonatan and El-Yaniv, Ran},title={Selective classification for deep neural networks},booktitle={NeurIPS},year={2017}}

@article{pedregosa2011,author={Pedregosa, Fabian and others},title={Scikit-learn: Machine learning in Python},journal={Journal of Machine Learning Research},volume={12},pages={2825--2830},year={2011}}

@article{vanderwalt2014,author={van der Walt, Stefan and Schonberger, Johannes L. and others},title={scikit-image: image processing in Python},journal={PeerJ},volume={2},pages={e453},year={2014}}
\end{document}